\documentclass[10pt,a4paper]{article}

\usepackage{amsmath}
\usepackage{amssymb}
\usepackage{graphicx}
\usepackage{url}
\usepackage{comment}
\usepackage[numbers,sort&compress]{natbib}

\usepackage{setspace}

\usepackage[left=1in,right=1in,top=1in,bottom=1in]{geometry}

\title{\bf Learning Distance between Mathematical Expressions}
\date{}

\author{\bf {Pavan Kumar Perepu}\\Indian Institute of Information Technology, Sri City, India\\Email: {pavan.ppkumar@gmail.com}}

\begin{document}

\maketitle

\begin{abstract}
For a given query in LaTeX format, retrieval of similar Mathematical Expressions (MEs) involves two steps. In the first step, distances between MEs are computed while the distances are sorted and top 'k' similar expressions are retrieved in the second step. To compute distances, standard string matching algorithms like Longest Common Subsequence (LCS), Levenshtein edit distance etc., have been used in the literature. In this paper, we have presented a novel approach of learning the distances using a deep learning model. We have proposed to use Siamese Network to learn distance between two MEs and we have chosen LCS based distance in our framework. We have trained and tested the network using 600 ME pairs and experimental results are reported on them.
\end{abstract}

{\bf keywords.} Mathematical Expression Retrieval, Longest Common Subsequence, Distance Learning, Siamese Network.

\section{Introduction}
\label{intro}
Given a mathematical expression (ME) in text format like LaTeX, retrieval algorithm \cite{ppkretrieval} matches it against a database of MEs and extracts similar expressions. Matching process involves computation of distance between two expressions using standard string matching algorithms like longest common subsequence (LCS), Levenshtein edit distance etc. The database expressions are then sorted based on distances and top 'k' similar expressions are retrieved. 

In our earlier works \cite{ppkretrieval, ppkppl}, we have applied LCS-based algorithm to compute distance between two MEs. LaTeX expressions are converted into an integer encoding format in which LaTeX keywords are mapped to their corresponding integers. A vocabulary of LaTeX keywords has been created, and each keyword is mapped to a unique integer. Length of LCS between two integer-encoded MEs has been used as a distance measure. 

In the literature, deep learning approaches have been used for ME retrieval \cite{mathyolo2022,  mathmultimodal2023, mathuse2024, mirkazemy2025, amador2025}. Recently, we have also proposed a deep learning framework to learn the semantic features of MEs and then these features are used for matching and retrieval \cite{ppkkais}.

In our present work, we have proposed a novel approach to learn LCS-based distance using a deep learning model. For this, we have used the Siamese network \cite{Koch2015SiameseNN}, which takes two integer-encoded MEs as input and computes the LCS-based distance. To the best of our knowledge, this is the first time the LCS distance between two MEs has been learned using a deep learning model. Instead of traditional LCS computation which takes quadratic time complexity, the above deep learning model can be used to compute the LCS distance. This deep learning based LCS computation has an advantage especially for matching larger mathematical and scientific documents. Though we have focused on LCS distance in our present work, proposed deep learning framework can trivially be adapted to learn any distance like Levenshtein edit distance. 

The rest of the paper is organized as follows: Section \ref{lcslearning} presents the deep learning model for distance learning. In Section \ref{results}, the experimental results are discussed, and the paper is concluded in Section \ref{conc}. 
 
\section{Proposed Approach: Distance Learning}
\label{lcslearning}
\begin{figure*}[t]
\centering
\includegraphics[scale=0.4]{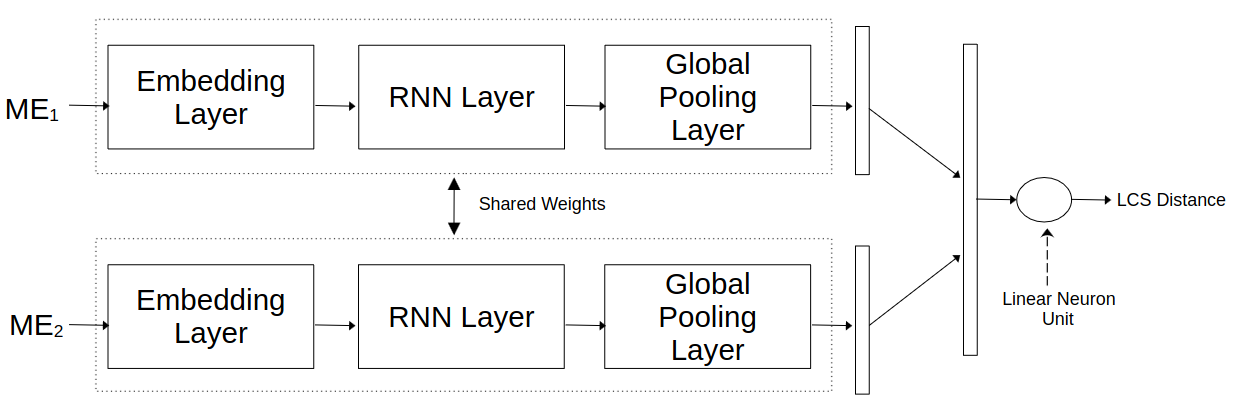}
\caption{Siamese Network Design for LCS Distance Learning between MEs.}
\label{MESiameseArch}
\end{figure*}

 In our previous work \cite{ppkretrieval, ppkkais}, we have created a vocabulary of LaTeX keywords, and each keyword is mapped to an integer label. LaTeX expressions are scanned and converted into an integer encoding format using this mapping table. Special start and end integer labels are used to enclose superscript and subscript expressions, recursively. For multi-line MEs like matrices, enumerated functions, special row and column delimiter integer labels are used. All variables are mapped to a unique integer as the retrieval algorithm should be independent of variable names (Eg: $x^2 + y^2$ and $p^2 + q^2$, should be treated the same). Consider a small LaTeX expression: \textbf{\textbackslash sum\_\{i\}x\_i} ($\sum_{i}x_i$). Its integer encoded symbol string \cite{ppkretrieval} is given by: 102, 1000, 1004, 1001, 1004, 1002, 1004, 1003. In our vocabulary, the integers, 102 corresponds to the LaTeX keywords for $\Sigma$ while the variables ($x$ and $i$) are mapped to 1004. Start and end integer symbols for superscript (subscript) expressions are denoted by 1000 and 1001 (1002 and 1003) respectively. In \cite{ppkretrieval, ppkkais}, the above preprocessing steps are discussed in detail.

An integer encoded LaTeX query expression is compared and matched with integer encoded database expressions using the LCS algorithm \cite{ppkretrieval}. LCS length or distance scores are then sorted  and top 'k' similar MEs are retrieved. In our present work, instead of computing LCS using dynamic programming approach, we have proposed to learn it using a deep learning model. Siamese Network is an inherent choice to match two patterns of any type such as image, video, text etc. \cite{Koch2015SiameseNN}. To train the network, similar and dissimilar pairs of patterns are created and weights are learned using contrastive or triplet loss functions \cite{Koch2015SiameseNN}. 

We have adopted and modified the Siamese Network architecture such that it learns the LCS distance between two integer encoded ME patterns. 
\subsection{Architecture}
The architecture has been shown in Fig. \ref{MESiameseArch} which is discussed below. 
\begin{enumerate}
\item Siamese architecture has two twin networks that share weights and an ME is fed to each of the twin networks/branches (shown in dotted boxes in Fig. \ref{MESiameseArch}). 
\item Each twin network has an embedding layer, one or more recurrent layers (RNN layers) and a global pooling layer. In our earlier work \cite{ppkkais}, the twin network has been used for ME semantic feature extraction. 
\item Input ME with $n$ integer-encoded symbols is fed as input to a twin network. 
\item Input ME with $n$ symbols is fed to a trainable Embedding layer which maps each symbol in the vocabulary to a compact/dense representation \cite{ppkkais}. The embedded vectors are represented by, \\$\vec{e}_t = Embedding(\vec{o}_t),\, t = 1 \text{ to }n$. \\The dimensionality of the embedding vector (Embedding Dimension) is a hyperparameter.
\item The sequence of the dense vectors is then fed to an RNN layer. Though one RNN layer is shown in Fig. \ref{MESiameseArch}, multiple layers can be added in the design. The output from the RNN layer is denoted by, \\$\vec{r}_t = RNN(e_t), \,t = 1 \text{ to } n$. \\The dimensionality of the vector, $\vec{r}_t$ is given by the number of neurons in the RNN layer (hyperparameter). 
\item RNN output vectors obtained for each ME symbol are fed to the Global (any of the maximum, minimum, average) pooling layer to obtain a single output vector that encodes the entire ME. 
The output from the global operation is denoted by, \\$\vec{g} = GlobalPool\{\vec{r}_1, \vec{r}_2, \cdots \vec{r}_n\}$. \\Global operation is required to accommodate variable-size MEs \cite{ppkkais}. Output of the Global pooling operation can be considered as the \textit{encoding} of the complete input ME. 
\item Let $\vec{g}_1$ and $\vec{g}_2$ be the encoding vectors obtained from the twin networks for the two corresponding input MEs, $ME_1$ and $ME_2$. These two vectors are combined or fused to form a composite vector, $\vec{g} = \vec{g}_1 \oplus \vec{g}_2$, where $\oplus$ can be any fusion operator like element-wise subtraction, cosine similarity, concatenation etc. 
\item The composite vector, $\vec{g}$, is finally fed to a fully connected dense layer with one neuron which predicts the LCS distance (between two input MEs). 

In \cite{ppkkais}, the architecture of the twin network along with illustrative examples, is discussed in detail. 
\subsection{Training}
\label{train}
Let $D=\{((x_1^i,x_2^i),d_i)\}, i = 1 \text{ to } N$, be the data samples. For the sample, $i$, $x_1^i$ and $x_2^i$ are two integer-encoded MEs (input pair) and $d_i$ is the actual LCS distance between them. Siamese network is a function, $f$, that takes an ME pair as input and computes the LCS distance between them, $d =f(x_1, x_2)$. The network is trained by minimizing the mean squared error ($MSE$) between actual and predicted LCS distances ($d_i$ and $\hat{d}_i$, respectively) over all the training samples:
\begin{center} $\displaystyle MSE = \dfrac{1}{N}\sum_{i=1}^N (d_i -\hat{d}_i)^2$ \end{center}

Once the network is trained, any new test sample ME pair can be fed to the network and the LCS distance between them is computed.
\end{enumerate}

\section{Experimental Results and Discussion}
\label{results}
For our earlier works \cite{ppkretrieval, ppkkais}, we have created our PACME database of 829 ME images from different fields like Algebra, Trigonometry, Calculus, etc., along with the corresponding LaTeX ground truth \cite{pacme}. 
\subsection{Model Training}
From our PACME database, we have chosen 600 integer-encoded ME pairs and computed the corresponding LCS distances between each pair. As discussed in Section \ref{train}, these 600 pairs along with the LCS distance values form the data samples to train the Siamese Network. Out of 600 samples, 60\% (378), 10\% (42), and 30\% (180) samples are used for training, validation and testing the model, respectively.

Theoretically, LCS distance values can range from 0 to $\infty$, and so we have normalized the values to $[0, 1]$, using the min-max scaling for training stability. We have implemented the model using Keras and Tensorflow Python libraries \cite{ppkkais}. We have performed hyperparameter tuning on the dimension of embedding, number of RNN layers, number of neurons in each RNN layer, etc., as discussed in the next subsection.
\renewcommand{\arraystretch}{1.5} 
\begin{table*}[t]
\centering
\caption{Model Performance with different hyperparameters. Best design is highlighted in bold font. Number of neurons in each layer is enclosed in parenthesis (Eg: (16, 32) means 16 neurons in the first layer and 32 neurons in the second  layer).}
\label{modelperf}
\scalebox{1}{
\begin{tabular}{|c|c|c|c|c|}
\hline
Number RNN layers & Number of neurons in each layer & $RMSE_{Train}$ & $RMSE_{Validation}$ & $RMSE_{Test}$\\ \hline
\hline
1 & (8) &0.17 & 0.15 & 0.17 \\ \hline
1 & (16) & 0.18 & 0.16  & 0.17 \\ \hline
1 & (32) & 0.18 & 0.17 & 0.17\\ \hline
1 & (64) & 0.19 & 0.17 & 0.19 \\ \hline
{\textbf{2}} & {\textbf{(8, 8)}} & {\textbf{0.17}} & {\textbf{0.15}} & {\textbf{0.16}} \\ \hline
2 & (8, 16) & 0.18 & 0.16 & 0.19\\ \hline
2 & (16, 16) & 0.18 & 0.15 & 0.17 \\ \hline
2 & (16, 32) & 0.18 & 0.16 & 0.17\\ \hline
2 & (32, 32) & 0.18 & 0.16 & 0.18\\ \hline
\end{tabular}}
\end{table*}
\subsection{Hyperparameter Tuning}
For each of the model hyperparameters, we have chosen a set of values (Grid Search \cite{ppkkais}) and some selected combination of hyperparameter values for network design are shown in Table \ref{modelperf}. In our experimentation, we have observed that the embedding dimension of 32, GlobalMaxPooling operation (among the minimum, average, and maximum operations) and element-wise subtraction for fusion of encoded vectors have given the better performance consistently. Similarly, for the RNN layer, LSTM (among variants like SimpleRNN, GRU, LSTM etc.) has given the better performance. 

For each combination/design, we have evaluated the model performance in terms of \textit{Root Mean Squared Error (RMSE)}, and the $RMSE$ values on training, validation and testing sets are shown in the table (rounded to two decimal places). The best design with the lowest $RMSE$ value is also highlighted (in bold font) in the table.

\section{Conclusions}
\label{conc}
In our present work, we have proposed to learn LCS distance between two MEs using a deep Siamese Network. Currently, we have trained and tested the network using 600 integer-encoded ME pairs along with the actual corresponding LCS distances. Once the network is trained, any new test ME sample pair can be fed to it and the LCS distance between them is computed. In our current design/framework, LCS distance is chosen. However, it can be trivially adapted to any other distance like Levenshtein edit distance. Although we have illustrated our design on a small dataset, in future, the model will be trained and tested on larger datasets. Further, it will be integrated with ME retrieval algorithm so that LCS distances between query and database MEs are computed using Siamese Network and top 'k' similar MEs are retrieved. We will also focus on theoretical time complexity analysis for the deep learning based LCS computation. 

\bibliographystyle{apalike} 
\bibliography{MathLCSLearningArxiv}

\end{document}